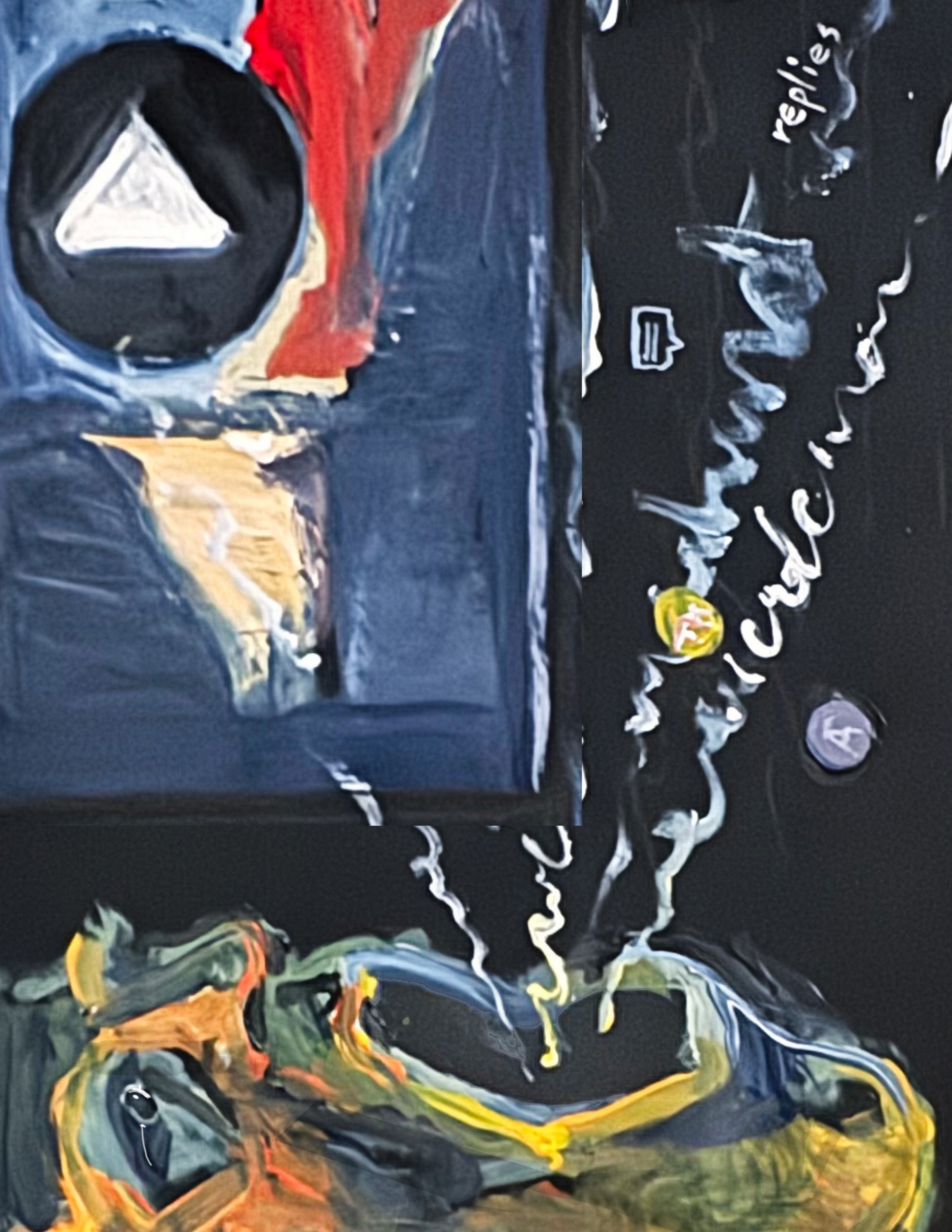
replies
A

# Mapping Affective Polarization in YouTube Shorts: A Data-Driven Analysis of Political Communication During the 2023–2024 Israel–Hamas War

Daniel Miehling — damieh@iu.edu
Indiana University Bloomington

## Abstract

This study examines the application of computational models, particularly Aspect-Based Sentiment Analysis (ABSA), to the analysis of political communication in online spaces. The paper provides an in-depth analysis of affective polarization in user-generated content on YouTube Shorts related to the 2023–2024 Israel–Hamas war. By analyzing a dataset comprising more than 3.4 million comments and replies, the study utilizes a fine-tuned DeBERTa-v3-large-absa-v1.1 model to trace subtle, nuance-driven sentiment pathways that reveal ideological inclinations toward geopolitical actors. The findings indicate a persistent negative sentiment toward Israel and Zionists, alongside a consistent positive sentiment toward Palestine and Palestinians. Overall, the study illustrates how affective polarization emerges as a reaction to state-funded media discourse. Beyond its methodological contributions, the paper addresses domain adaptation, demonstrating that language imbued with evaluative and emotional undertones can be analyzed and quantitatively assessed to characterize political discourse within Web 2.0 ecosystems. Furthermore, it connects these dynamics to broader discussions surrounding polarization in digital mainstream environments.

## Introduction

Polarization and emotional expression in online discourse increasingly shape how publics engage with global conflicts. Yet much of the communication research on the discourse surrounding the Israel–Hamas war still relies on small-scale qualitative studies (Becker et al., 2023; Gruber et al., 2024; Jikeli, 2023; Yarchi & Boxman-Shabtai, 2025). This paper contributes to the advancement of computational communication research by showing the domain adaptation of Aspect-Based Sentiment Analysis (ABSA) to politically charged discourse (Yang et al., 2023). As a subfield of Natural Language Processing (NLP), ABSA has previously been used to evaluate user responses on restaurant reviews or product purchases from online retailers. However, since ABSA enables fine-grained distinctions between multiple entities (aspects) within a given text unit, researchers employ it to examine nuances between them, particularly in web corpora where each unit receives a sentiment polarity score that allows information extraction at large scale. More recently, ABSA has been adopted to analyze political communication on social media posts (Amendola et al., 2024; Wan et al., 2024), which in this study is supported by syntactic preprocessing to facilitate aspect-level information extraction relevant to polarization dynamics. Through large-scale quantitative analysis of user-generated content, it showcases how ABSA can be effectively applied to map ideological polarization on YouTube. In particular, the paper assesses the utility and limitations of ABSA (Hua et al., 2024; Mughal et al., 2024; Zhang et al., 2022) in highly politicized domains.

Visual content such as YouTube Shorts has become crucial for studying “affective polarization” (Druckman & Levendusky, 2019; Iyengar et al., 2019). In this study, affective polarization is understood not in its narrow partisan sense but as the emotional and moral alignment of users within competing digital communities (Nordbrandt, 2023; Lerman et al., 2024). It manifests in evaluative language directed toward collective actors such as Israel, Zionists, or Palestinians, revealing how sentiment operates as a proxy for ideological stance. Unlike text-dominant platforms, Shorts are driven by algorithmic recommendation systems and participatory digital communities. They create a hybrid space where mainstream journalism intersects with user-generated discourse. However, computational communication research has not extensively studied these environments. Examining YouTube Shorts provides insight into how state-funded news outlets and their audiences co-construct digital narratives. Thus, this study analyzes user-generated content on YouTube to understand how mainstream platforms mediated by algorithms transform sentiment into ideology.

Following Hamas’s attacks on Israel on October 7, 2023, an immense amount of online news coverage was accompanied by an explosion of user-generated content (Alamsyah et al., 2024; Miner & Ortega, 2024; Steffen, 2025). While prior research on online communication during global crises has primarily examined Twitter and fringe platforms (Beinart, 2024; Mok & Basha, 2024; Mustafa et al., 2025), YouTube, currently the second most visited website worldwide, has become central to algorithmically accelerated political communication, with millions of users engaging in emotionally charged discussions (Chauhan & Meena, 2019; Rose & Amanullah, 2023; Violot et al., 2024).

This study offers empirical evidence of how evaluative language and sentiment shifted in response to the October 7 events and their aftermath. Drawing on a year-long corpus of more than 3.4 million YouTube comments and replies posted below short videos by four state-funded media outlets (Al Jazeera English, TRT World, BBC News, and Deutsche Welle), the analysis employs NLP to track sentiment toward key entities, including Jews, Israel, and Zionists, as well as Palestinians, Muslims, and Hamas.

Building on prior studies that leveraged ABSA models to identify linguistic patterns of polarization, whether within echo chambers (Amendola et al., 2024), in discourse surrounding the Russia–Ukraine war (Sirisha & Chandana, 2022), or in political communication about Brexit (Vorakitphan et al., 2020), this paper extends that research to YouTube. It examines how users express ideological alignment through emotionally charged language in this platform-specific context.

Methodologically, this study situates ABSA as a bridge between computational linguistics and communication research (Gold et al., 2018; Mughal et al., 2024; Yang et al., 2023). It introduces a computational framework to capture fine-grained evaluative alignments in large-scale online discussions and reflects on how such models can be adapted, validated, and interpreted within the context of political communication. Thus, the study addresses a central question in computational communication scholarship: Whose voices, framings, and linguistic affects dominate public conversations? How are these evaluative cues encoded in polarized digital environments? Therefore, this study focuses on emotive and ideological signals in user-generated discourse, using evaluative language as an indicator to track shifts in sentiment and conceptualize affective polarization on the mainstream platform YouTube.

## Related Work

Research on political communication online has increasingly examined how language, emotion, and ideology interact in large-scale digital publics. A growing body of computational research has shown that affective polarization can be identified and modeled using linguistic cues in social media posts (Amendola et al., 2024; Lerman et al., 2024; Muñoz et al., 2024). While many studies rely on global sentiment averages or stance detection, recent approaches emphasize more granular representations such as ABSA, which links evaluative polarity to entities or so-called aspects (Hua et al., 2024; Mughal et al., 2024; Zhang et al., 2022). ABSA enables researchers to distinguish, for instance, between positive sentiment toward one actor and negative sentiment toward another within the same message, thereby providing a richer picture of discursive alignment and opposition.

Previous applications of ABSA to political or crisis communication have focused primarily on discourse events, including analyses of the Russia–Ukraine conflict, Brexit discourse, or echo-chamber dynamics on Twitter (Amendola et al., 2024; Sirisha & Chandana, 2022; Vorakitphan et al., 2020). These studies highlight the potential of fine-grained sentiment modeling but also reveal challenges of domain adaptation, cross-platform variation, and interpretability when models are applied to unseen data. This paper builds on both research traditions. From computational linguistics, it uses ABSA and dependency-parsing as tools for extracting structured sentiment relations (Dozat & Manning, 2017; Gold et al., 2018; Yang et al., 2023). From communication research, it adapts the analytical focus toward understanding how evaluative language functions within polarized publics (Lerman et al., 2024; Muñoz et al., 2024). By integrating these perspectives, the study aims to demonstrate how users position themselves, their allies, and their adversaries online over time and across media outlets.

## Research Questions

The study addresses three research questions:

**RQ1:** How can ABSA be used to identify affective polarization and ideological alignment in large-scale user-generated discourse about the Israel–Hamas war?

**RQ2:** How does sentiment toward key aspect terms, such as Israel, Zionists, Palestine, and Hamas, evolve across state-funded news outlets over time?

**RQ3:** What discursive and semiotic patterns underlie polarized user responses, and how do these patterns manifest in user-generated discourse?

Together, these questions guide an investigation linking large-scale computational analysis with qualitative insights into the interplay of sentiment and political alignment in user-generated content, revealing patterns of affective polarization.

## Methodology

The methodological framework employed in this study builds on a previously validated pipeline for ABSA, which demonstrated high inter-annotator agreement and reliable performance in a related domain (Miehling et al., 2025). In contrast to earlier implementations, this paper provides more comprehensive and accessible documentation of the workflow, tailored to an interdisciplinary audience. Accordingly, only key performance metrics are reported to establish model reliability.

To operationalize the conceptual framework for studying affective polarization, the analysis combines dependency parsing (Dozat & Manning, 2017) as a preprocessing step, and ABSA (Yang et al., 2023) for large-scale sentiment analysis to detect emotive signals encoding ideology. Additionally, a curated seed list is used to trace historically and morally charged vocabulary.

### Micro-Patterns and Ideological Alignment

Using computational methods, the study examines who or what is being discussed in user-generated discourse and how those aspects are evaluated. This includes instances where users express positive sentiment toward Palestinians and negative sentiment toward Zionists in the same sentence. ABSA functions like a linguistic microscope, revealing stances rather than quantifying words, and showing how affect and ideology are encoded in evaluative language. Aggregating micro-level evaluations across time and outlets allows us to trace macro-level patterns of alignment, identifying which actors are consistently positioned together or opposed, and how these transformations shift over time. In other words, ABSA as an NLP-based approach enables ideological mapping and the measurement of polarization, not based on hashtags or network connections, but through the analysis of semantic evaluations using models fine-tuned on domain-specific language.

## Why YouTube Shorts Matter

According to Similarweb,[1] YouTube has become the second most visited website worldwide in 2025, and a central hub for multimodal political discourse, where comment threads may function as venues for public argumentation and ideological signaling. The platform’s Shorts format—vertical, often under-60-second videos modeled after TikTok—has amplified this function by condensing communication into affectively charged, attention-optimized snippets (Duan et al., 2024; Violot et al., 2024).

In the context of conflict reporting, this brevity often compresses complex issues into emotionally saturated visuals and slogans, minimizing contextual nuance while maximizing engagement (Cakmak et al., 2025; Yang et al., 2024). Previous research suggests that recommendation algorithms that prioritize watch time, click-through rate, and comment activity further incentivize polarizing and sensational content (Habib & Nithyanand, 2025). These mechanisms transform Shorts into a socio-discursive infrastructure that accelerates ideological exposure and fosters parasocial interaction (Horton & Wohl, 1956), where users develop perceived intimacy with political figures or their digital peer-group.

## Dataset Collection

The empirical data was obtained via the official YouTube API.[2] The collection began two weeks after the Hamas-led attacks on Israel on October 7, 2023. Because of the unpredictability of the escalation, no pre-event baseline was scraped. The dataset thus focuses on tracking how online sentiment evolved in response to conflict-related discourse events (e.g., military operations, commemorations, and diplomatic interventions) over a one-year period ending October 7, 2024.

Table 1. Corpus Statistics Across Media Outlets

| Outlet | Videos | Comments | Users |
| --- | --- | --- | --- |
| DW | 84 | 9,172 | 6,521 |
| AJ | 958 | 1,187,470 | 388,384 |
| BBC | 70 | 23,039 | 13,517 |
| TRT | 1,258 | 2,224,981 | 773,773 |
| Total | 2,370 | 3,444,662 | 787,153[3] |

To narrow the scope, the focus is on four state-funded media outlets representing diverse geopolitical perspectives: TRT World (Turkey), BBC News (United Kingdom), Al Jazeera English (Qatar), and Deutsche Welle (Germany).[3] These channels collectively published 2,370 Shorts on the war, protests, and related geopolitical topics, generating over 3.4 million user comments and replies by 787,000 distinct users. The resulting corpus thus captures a broad cross-section of global, multilingual public discourse in an algorithmically mediated environment.

A follow-up rescrape conducted two months after the initial data collection revealed that a significant portion of content—particularly on BBC videos—had been deleted or made inaccessible. This illustrates the unstable nature of political discourse on mainstream platforms, where user-generated content can be rapidly removed, obscured, or altered.

## Preprocessing, Annotation, and Model Training

Figure 1 visualizes the overall data workflow, from collection to analysis. As a first pre-processing step, dependency parsing was performed using the biaffine parser implemented in SuPar library (Dozat & Manning, 2017).

The input was filtered to exclude texts with less than 40% English content, as detected by the langdetect library, before proceeding with aspect-term extraction. To prepare the comments for annotation, each text was first split into smaller linguistic units to ensure that every time an aspect term (e.g., Israel, Palestine, or Hamas) appeared in a sentence, it gen-erated a new entry in the dataset. In other words, one comment could yield multiple aspect–sentence pairs if several entities were mentioned. This dependency-based segmentation made the data easier to annotate and allowed sentiment to be linked directly to the specific actors being discussed and facilitated more precise identification of aspect-targeted sentiment expressions (Ide & Pustejovsky, 2017; Kübler et al., 2009). Consider the following example:

(1) Both have been shut by Israel since Hamas launched an unprecedented attack on southern Israel on the 7th of October.

[1] Similarweb (https://www.similarweb.com/top-websites/)

[2] See documentation: https://developers.google.com/youtube/v3/docs

[3] While TRT World is publicly funded but editorially autonomous, the other outlets are formally state broadcasters.

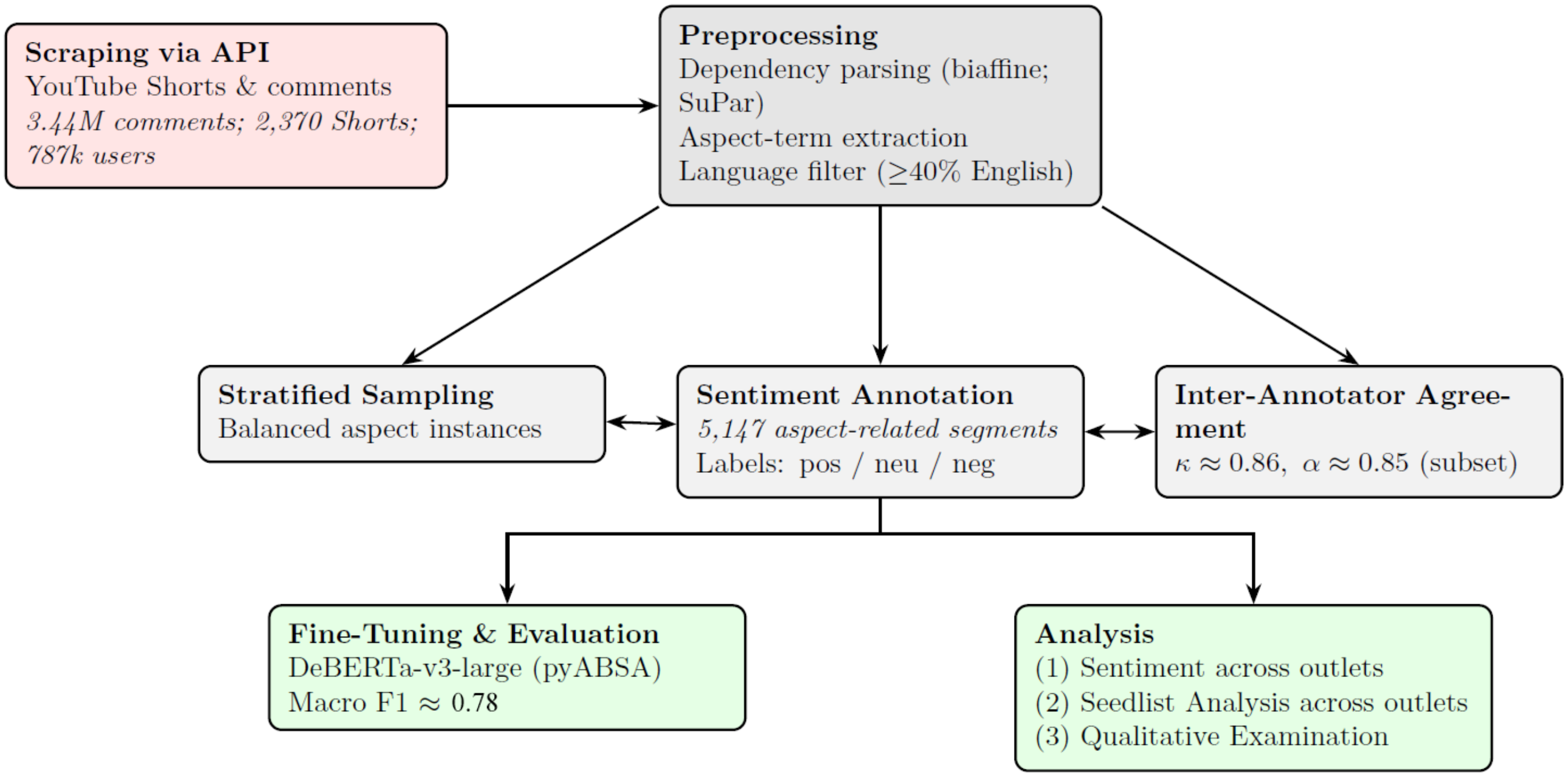

**Figure 1.** Pipeline Overview for Identifying Affective Polarization on YouTube.

In sentence (1), Israel appears as the object of the preposition by in the main clause headed by shut, while Hamas is the nominal subject (nsubj) of the subordinate predicate launched. As illustrated in Figure 2, the two dependency trees capture these distinct structures: one rooted at shut with Israel marked as the aspect (neutral sentiment, 0.976), and the other rooted at launched with Hamas as the aspect (negative sentiment, 0.990).

For model training, a stratified sampling ensured a balanced distribution of aspect instances across outlets and categories. A subset of 5,147 aspect-related segments was manually annotated for sentiment polarity (positive, neutral, negative) using Label Studio (Tkachenko et al., 2025). All annotations were conducted by domain experts with extensive knowledge of discourse-specific language. This enabled fine-grained analysis in which distinctions between multiple entities within the same sentence became possible.

**Table 2.** Overall Sentiment Classification Performance (DeBERTa-v3).

| Class | Prec. | Rec. | F1 | Support |
| --- | --- | --- | --- | --- |
| Negative | 0.74 | 0.84 | 0.79 | 1,855 |
| Neutral | 0.78 | 0.72 | 0.75 | 1,950 |
| Positive | 0.85 | 0.78 | 0.81 | 1,342 |
| Accuracy | 0.78 | | | |
| Macro avg | 0.79 | 0.78 | 0.78 | 5,147 |
| Weighted avg | 0.78 | 0.78 | 0.78 | 5,147 |

As shown in example (2), the model detects a negative sentiment toward Israel, while the sentiment toward Palestine is neutral. However, they both co-occur within a strongly antagonistic comparative frame:

(2) Israel is the same for Palestine as Hitler was for them.

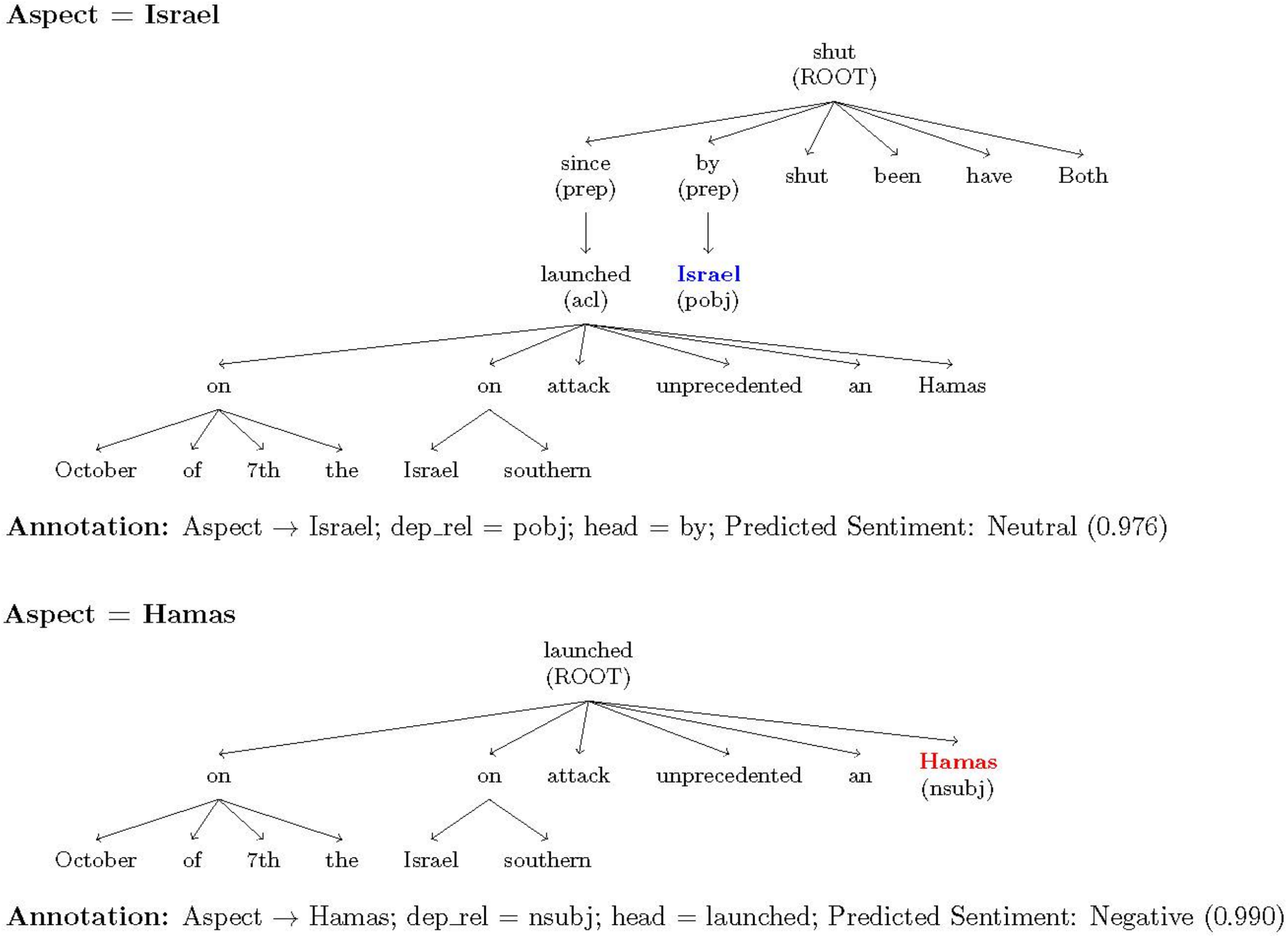

Figure 2. Dependency Parsing.

Some statements, however, lack explicit intent markers, employ sarcasm, irony, or rhetorical questions. To address this, annotations were conducted conservatively, relying on domain-specific expertise and established patterns of dog whistles and coded language. When ambiguity persisted and no additional cues could be inferred from videos or user-generated content, a neutral label was applied. Despite this cautious approach, certain ambiguous cases remained unresolved.

Inter-annotator reliability reached Cohen's $\kappa = 0.86$ and Krippendorff's $\alpha = 0.85$ on a held-out, stratified sample of 500 segments. In total, the annotation comprised seven aspect terms that were used to draw inferences on the data, including Palestine, Palestinians, Israel, Zionists, Hamas, Jews, and Muslims. The 5,147 aspect-related segments were then used to create the training and test data using an 80/20 random split to fine-tune a DeBERTa-v3-large model implemented via PyABSA (Yang et al., 2023). Training was conducted on an NVIDIA A100 GPU with five epochs and cosine learning-rate scheduling, achieving a macro F1 of 0.78 (see Table 2). Prior to this study, several transformer architectures, including the DeBERTa-v3-base model (He et al., 2023), were fine-tuned and evaluated.

When compared for accuracy and performance on the ABSA task, the model introduced in this study outperformed its predecessors, demonstrating robust performance on large-scale data.

While augmenting the dataset could potentially improve model accuracy, synthetic examples were not included. Class imbalance on certain aspect terms (e.g., Zionists or Hamas) revealed little to comparatively no positive examples in the dataset. This highlights just one of many difficulties that arise in heavily noisy, user-generated content, while also providing transpar-ency on the challenges of domain adaptation beyond purely computational experiments in NLP.

### Seed List Analysis

To examine how narrative framing operates in discourse surrounding the Israel–Hamas war, a targeted seed list analysis was conducted using 720 unique tokens. Seed lists or domain-specific lexicons have been widely applied in social media research to identify moral, ideological, and affective cues in polarized discourse. Such lexicons serve as interpretable tools for tracing recurrent ideological or moral language patterns across large-scale corpora, complementing model-based sentiment analysis. The tokens used here were derived from prior research (Becker et al., 2023; Beinart, 2024; Jikeli & Miehling, 2025; Miehling, 2024; Mustafa et al., 2025; Rose & Amanullah, 2023; Schwarz-Friesel, 2025; Topor, 2024) and iteratively expanded during qualitative annotation, capturing recurring tropes associated with key aspects used to validate and fine-tune the model. The seed list was applied to dependency-parsed sentences in which aspect terms functioned as syntactic heads or core arguments, allowing the identification of discourse patterns where ideologically charged terms are structurally linked to focal entities such as Israel, Hamas, or Palestine.

## Findings

The findings of this study are presented through a three-part, empirical framework to examine affective polarization and narrative framing in discourse surrounding the Israel–Hamas war: (1) sentiment aggregations over time, and across outlets; (2) quantitative insights from a seed list analysis linking frequently occurring terms to aspect terms to detect ideological framing; and (3) qualitative interpretations of representative discourse segments. Taken together, these components capture linguistic expressions, emotional tone, and the structural embedding of controversial narratives in the comment and reply sections of short videos.

### Sentiment Across Outlets

Figure 3 presents sentiment aggregations on a longitudinal scale, while Table 3 summarizes aspect-level sentiment across four state-funded outlets. Together, they reveal systematic differences in how aspect terms are evaluated and highlight temporal shifts in sentiment intensity.

Hamas receives strong negative sentiment across all outlets (63–73%), with only minimal positive sentiment (BBC: 3.4%; TRT: 2.9%). Israel shows a comparable pattern, particularly in Al Jazeera (56%) and TRT (49%), while BBC and DW display slightly more balanced sentiment (around 13–14% positive). Zionists receive overwhelmingly negative sentiment in the outlets in which the aspect appears, reaching 90.0% negative

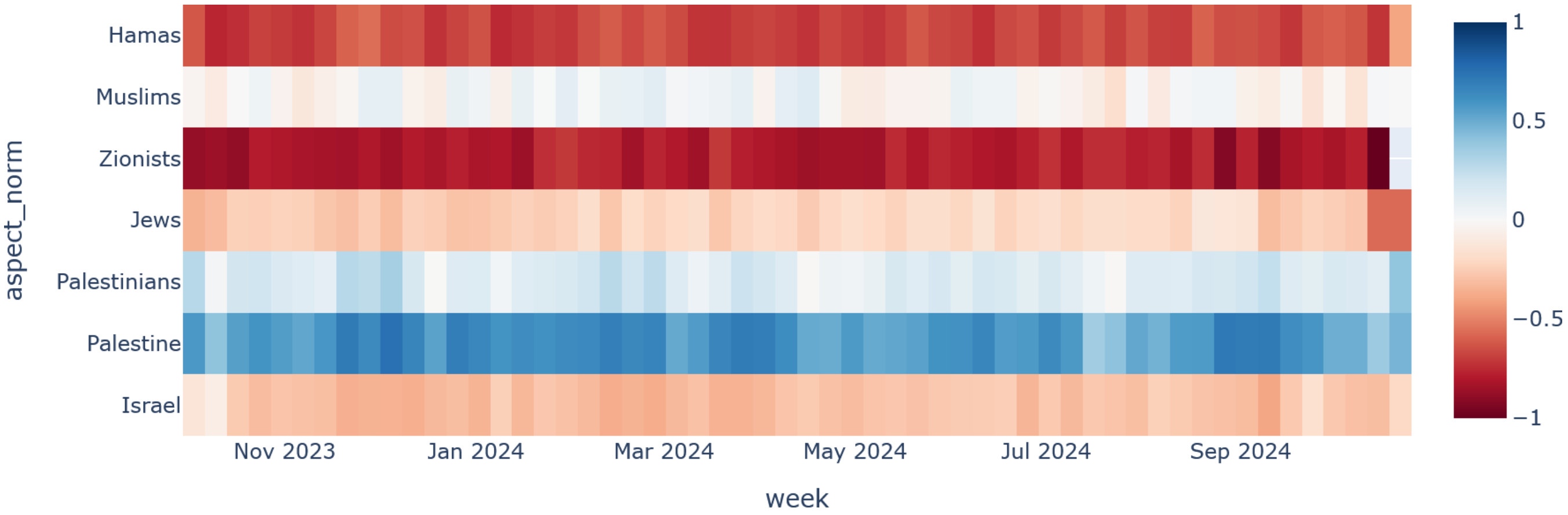

**Figure 3.** Aspect-Level Sentiment Heatmap Over Time. Darker Red Shades Indicate Higher Proportions of Negative Sentiment, Lighter Tones Represent Neutral Sentiment, and Blue Shades Mark Positive Sentiment. The Visualization Highlights Strong Negative Sentiment Toward Hamas, Israel, and Zionists, Contrasted With Positive Sentiment for Palestine and Primarily Neutral Sentiment Toward Muslims.

Table 3. Sentiment Distribution (%) by Aspect and Outlet.

| | AJ | | | BBC | | |
|---|---|---|---|---|---|---|
| Aspect | Neg. | Neu. | Pos. | Neg. | Neu. | Pos. |
| Hamas | 72.6 | 24.8 | 2.6 | 71.2 | 25.4 | 3.4 |
| Israel | 56.2 | 30.8 | 13.0 | 51.0 | 36.2 | 13.0 |
| Jews | 43.9 | **47.5** | 8.6 | 42.7 | **50.8** | 6.5 |
| Muslims | 66.7 | 33.3 | 0.0 | 44.7 | 42.3 | 13.0 |
| Palestine | 15.3 | 20.0 | **64.7** | 25.4 | 36.0 | **38.6** |
| Palestinians | 25.3 | 35.0 | 39.6 | 32.4 | 41.2 | 26.4 |
| Zionists | **88.6** | 10.8 | 0.6 | 90.0 | 10.0 | 0.0 |
| | DW | | | TRT | | |
| Aspect | Neg. | Neu. | Pos. | Neg. | Neu. | Pos. |
| Hamas | **63.2** | 34.4 | 2.5 | 73.2 | 23.9 | 2.9 |
| Israel | 48.8 | 36.8 | 14.4 | 48.5 | 34.4 | 17.1 |
| Jews | 0.0 | **100** | 0.0 | 34.2 | **54.3** | 11.5 |
| Muslims | — | — | — | 28.5 | 44.6 | 26.9 |
| Palestine | 21.7 | 31.9 | **46.5** | 14.7 | 18.7 | **66.7** |
| Palestinians | 28.2 | 45.1 | 26.7 | 25.7 | 35.2 | 39.1 |
| Zionists | — | — | — | **82.4** | 16.5 | 1.1 |

Sentiment in bold/underlined shows the highest percentages sentiment in BBC, 88.6% in AJ, and 82.4% in TRT, while rarely appearing in a positive context. This persistent sentiment toward Israel and Zionists—often on par with or exceeding that toward Hamas—indicates a normalization of anti-Israel and anti-Zionist framings in mainstream discourse.[4]

By contrast, Palestine attracts the most positive sentiment, particularly in AJ (about 64%) and TRT (around 66%), while Jews tends to be more neutral in AJ (around 47%) and TRT (around 54.3%). Overall, the analysis illustrated in Figure 3 shows how sentiment varies in intensity and across aspect terms over time, revealing how affective polarization unfolds through competing moral narratives—for instance, Israel framed as aggressor or colonial, and Palestinians as victims or symbols of resistance. These narratives are discussed in detail in the following section.

## Seed List Analysis Across Outlets

To complement the sentiment analysis, a targeted seed list approach was used to trace how morally and ideologically charged vocabulary clusters around key aspect terms. This analysis moves beyond polarity scores to reveal the moral and historical associations that structure user discourse on the 2023–2024 Israel–Hamas war.

The analysis reveals an imbalanced use of morally charged language across different aspects. Mentions of Israel co-occur disproportionately with accusatory terms such as terrorism, genocide, and Nazism (see

[4] See the Appendix for a detailed overview of frequencies by aspect and outlet. User-generated content in DW only discusses Jews in one instance, whereas Muslims and Zionists are completely absent from this subset of the corpus.

**Table 4.** Top 10 Seed Terms Associated with Each Aspect Term.

| Aspect | Top 10 Targeted Seed List Terms per Aspect |
| --- | --- |
| Israel | terrorist (22,192), genocide (17,996), apartheid (5,068), terrorism (4,407), settler (2,308), holocaust (2,198), nazis (1,963), occupier (1,561), resistance (1,472), genocidal (1,283) |
| Hamas | terrorist (22,895), genocide (7,625), terrorism (3,258), resistance (1,359), jihad (972), apartheid (947), nazis (765), holocaust (763), settler (715), martyr (607) |
| Palestinians | genocide (7,507), terrorist (6,745), apartheid (2,165), settler (1,901), terrorism (1,500), holocaust (1,323), occupier (1,053), nazis (1,018), resistance (950), nakba (728) |
| Palestine | genocide (11,839), terrorist (7,686), apartheid (2,437), terrorism (1,749), holocaust (1,284), settler (1,240), occupier (1,137), resistance (989), nazis (871), israhell (853) |
| Jews | genocide (4,138), terrorist (2,756), holocaust (1,922), nazis (1,870), apartheid (1,224), nazi (891), settler (822), terrorism (715), racist (631), occupier (572) |
| Zionists | genocide (902), terrorist (898), nazis (700), apartheid (430), resistance (288), holocaust (235), settler (219), nazi (195), racist (176), terrorism (176) |
| Muslims | terrorist (1,471), genocide (1,232), terrorism (424), jihad (295), apartheid (273), martyr (211), racist (181), occupier (180), Islamist (172), holocaust (157) |

Table 4). Specifically, Israel is connected to 26,599 terror-related tokens (terrorist: 22,192; terrorism: 4,407) and nearly 18 thousand mentions of genocide, compared to 26,153 terror-related and 7,625 genocide-related references for Hamas. While quantitative co-occurrence cannot capture full narrative complexity, the distribution suggests that the delegitimization of Israel often coincides with postcolonial framings that characterize Jewish identity as racist, alleged superiority, or as dominant (Berkovits, 2022; Gruber, 2022).

A closer look at individual terms illustrates this dynamic. The term genocide appears unusually often in connection with both Israel (17,996 instances) and Palestine (11,839 instances), suggesting an imbalanced yet interdependent moral framing. A close reading of a held-out sample shows that for Israel, genocide appears predominantly as an accusatory label (“Israel is committing genocide”), while for Palestine and Palestinians it functions mainly as a victimization descriptor (“genocide against Palestinians”). This pattern reflects affective polarization across competing narratives, in which actors are persistently characterized as perpetrators or victims. As a result, the term genocide frequently co-occurs both as a general accusation and as a marker of collective victimhood.

Looking at seed list terms with lower frequencies, Hamas also co-occurs with resistance (1,359), jihad (972), and martyr (607), indicating a lexical normalization of militancy through resistance-related terminology, where acts of violence are discursively reframed as legitimate or heroic struggle.

Sentences linked to aspect terms further reflect postcolonial critique, portraying Jews as “white oppressors,” “Zionists as racists,” and “Israel as a colonial power.” Conversely, Palestinians are often described through terrorism-related language, underscoring the emotional and moral intensity of user-generated discourse. While syntactic proximity and semantic categorization reveal macro-level tendencies, contextual interpretation requires the complementary depth of qualitative, corpus-linguistic analysis.

## Qualitative Examples of Affective Polarization

This section summarizes the macro-insights that highlight linguistic expressions closely linked to polarizing expressions. The chosen examples serve to emphasize why they circulate so effectively online. The model detected not just isolated insults, but also speech patterns that reveal the complex interplay between language, emotion, and ideological alignment.

**Visual Amplifiers:** Emojis often serve as ideological cues. As semiotic markers, they function as emotive signals that reveal information about belonging and identity. They establish a rhythm and a framework for ritualized celebration that, as shown in (3), sometimes increases the potential to translate calls for solidarity into covert calls for violence.

(3) Victory ✌️ to HAMAS — HEZBOLLAH — IRAN . . . Allahu Akbar Free Palestine 🇵🇸🇵🇸🇵🇸💚☪️ Allahuakhbar Malaysia 🇲🇾🇲🇾🇲🇾🔻🔻🔻.

Combinations of emojis and all-caps suggest how textual and visual amplifiers merge to intensify affective tone in comment and reply sections. Emoji sequences as in (3) and (4), frequently accompany slogans such as “Free Palestine” or denunciations of Zionism:

(4) Zionist Shaitanyahu, Palestinians are the Owner of Palestine. Land Grabers are not Owner. 👹🤬👿

These sequences may serve to amplify affective tone or signal an ideological stance. Across the corpus, emojis occur extensively: 18.1% of all classified sentences (181,095 of 1,000,750)[5] contain at least one emoji. This prevalence underscores their role as affective intensifiers in digital discourse and highlights the need to treat semiotic cues as central to contemporary political communication. Yet, interpretation often requires domain-specific knowledge, as meanings and emotional valences may diverge across communities.

**Lexical Amplifiers:** A qualitative comparison of high co-occurrences from the seed list analysis shows that users frequently employ all caps, as in (5), and stacked evaluative nouns (e.g., “colonial…genocidal… terror Zionist”) to condense moral judgment and signal historical analogy. In polarized discourse on

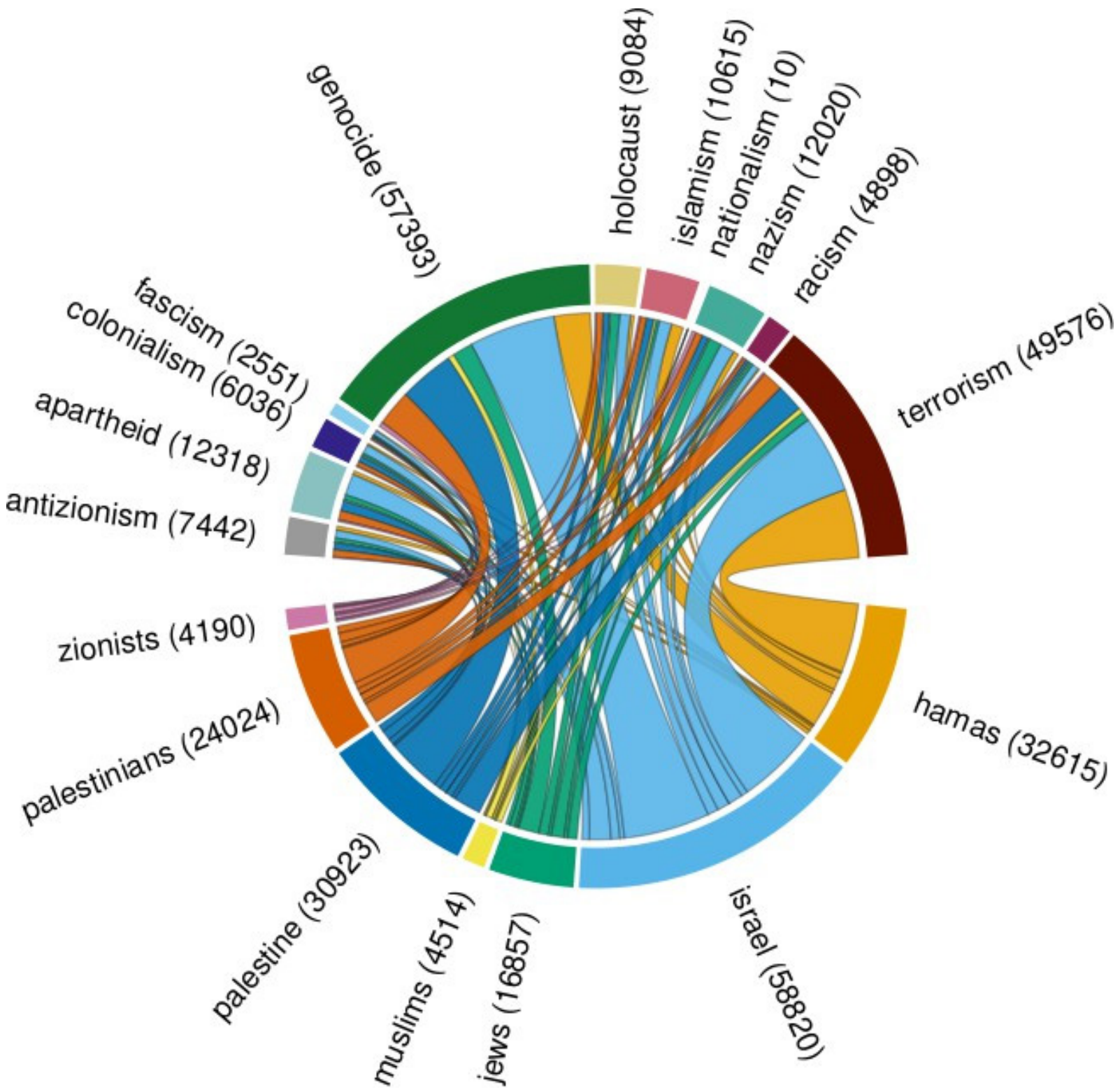

**Figure 4.** The chord diagram illustrates co-occurrences between aspect terms (Israel, Hamas, Jews, Palestine, etc.) and morally or ideologically charged seed list terms (terrorism, genocide, apartheid, Holocaust, etc.). The thickness of the ribbons indicates frequency of co-occurrence in dependency-parsed sentences.

5 1,000,750 sentences that contain more than 40% English and at least one aspect term.

YouTube, “Zionist” functions primarily as a pejorative label, enabling hostility to be expressed through ostensibly political vocabulary:

(5) No Israel is a COLONIAL SETTLER PROJECT. It is an APARTHEID GENOCIDAL-TERROR ZIONIST and THE ONLY DEMOCRACY in the Middle East.

(6) Disinvest in Israel and boycott all investments that supported arms manufacturing or Settler Violence or Genocide in Palestine.

Fixed collocations such as “apartheid genocide” operate as semantic amplifiers, fusing historically charged accusations into a single moral frame. These constructions increase the potential to intensify delegitimization by embedding Israel, as shown in (6), within a narrative of systemic violence.

**Conceptual Ambiguity:** Conceptual ambiguity emerges in phrases such as “Free Palestine from Hamas” and “Free pagers for Palestine.” While both share key lexical terms (e.g., “free” and “Palestine”), their pragmatic meaning differs substantially. The former conveys an anti-Hamas stance within a pro-Israel frame, whereas the latter refers to the Israeli cyberattack that detonated communication devices. Without domain knowledge, automated classifiers may misinterpret such phrases. This illustrates how surface-level lexical cues can obscure the pragmatic and ideological intent of a message. Overall, the analysis reveals a high frequency of lexically true-positive content implying opposing evaluative stances. It also exposes camouflage strategies common on social media (e.g., irony, sarcasm, and coded antagonism) that challenge automated detection:

(7) Israel has the right to defend itself from innocent children, and elderly people…what coward Free, free Palestine.

Here the user expresses irony: The phrase “Israel has the right to defend itself” appears supportive but is followed by “from innocent children and elderly people,” inverting its meaning. This rhetorical twist transforms a pro-Israel justification into a critique, implying that Israel targets civilians rather than combatants. Fine-grained annotation is therefore essential to capture how domain-specific language evolves, how terms shift between ameliorative and pejorative meanings, and how semantic nuance interacts with affective framing. Retraining and fine-tuning classifiers are necessary to identify these domain-specific nuances.

**Selective Approval:** Selective approval refers to the conditional acceptance of Jewish identity only when it aligns with anti-Israel or anti-Zionist positions. This pattern of discourse distinguishes between “good” and “bad” Jews, granting approval to those who repudiate Israel’s legitimacy while discrediting those who affirm it.

(8) There are plenty of Jewish people fighting for Palestinian independence; we should not conflate Jewish people with the genocidal state of Israel.

(8) exemplifies the recurring “good Jew/bad Zionist” distinction—a form of pseudo-inclusion that ultimately reinstates exclusion. The user refers to a small inner-Jewish minority known for its anti-Israel stance, which participated in several anti-Israel demonstrations and rallies in New York and London during the period when this dataset was collected. The example illustrates a frequent pattern in cases where the model identifies positive sentiment toward Jews: many users on YouTube highlight this minority as proof that “Jews are only good” if they reject Israel’s right to self-determination. Qualitative inspections of positive sentiment toward Jews indicates that much of it centers on such references, where affirmation is conditional on opposing Israel.

**Potential Support for Terrorism and Denial:** Across the corpora, the empirical data reveals instances in which emotional grammar signals ideological alignment. Users frequently question or reject verified information, as in (9):

(9) This is not true. Western media are spreading rumours against Palestine. Can you give me a proof that Hamas warriors killing babies????

Common phrases such as “Can you prove…” function to delegitimize evidence that Hamas murdered civilians, reframing documented atrocities as propaganda. Other users rearticulate militant violence as collective self-defense, as shown in (10):

(10) Hamas is resistance by the people of Palestine.

This type of phrasing normalizes terrorism by using the language of national liberation. In its most extreme form, emotional escalation can lead to explicit incitement, as seen in (11):

(11) Kill every Israel soldier who attack on Falastin,Hamas.

While users in these examples do not explicitly express antisemitic attitudes, what becomes evident is that ABSA not only helps to identify ideological alignment but also exposes content that potentially endorses terrorism through highly emotionalized speech acts.

These examples highlight three distinct discursive tactics in the corpus: (a) denial and rejection of hostile evidence, (b) moral reframing that normalizes militant actors as legitimate resistance, and (c) explicit advocacy of violence. For automated systems, each of these patterns brings its own set of problems: Denial may appear as skepticism, while legitimizing language can seem like taking a stance or showing solidarity. This study was limited to English content, and data preprocessing revealed extensive use of mixed-language content, which was eventually filtered out. The examples may only reflect a small part of the corpus, but they raise important questions about how to effectively detect such content in unsupervised sentiment detection while minimizing false positives.

## Discussion

In the age of polycrisis, Web 2.0 is rife with affective polarization, disinformation, and conspiracy fantasies. The empirical data from this study underscores this trend. Ongoing wars, such as those between Ukraine and Russia and between Israel and Hamas, have accelerated the dissemination of content, flooding digital platforms with emotionally charged, horrifying imagery. As the examples in this study suggest, affective polarization is widespread across the mainstream web.

In response to the first research question (RQ1), large-scale analysis using ABSA yields robust results that highlight the impact of user-generated content on YouTube and demonstrate how emotional and ideological alignment can be identified over time using Natural Language Processing. The ABSA model captures not only overt expressions of hostility but also implicit, moralized, and covert forms of polarization. In this domain, competing moral narratives portray Israel as colonial and genocidal, while Palestinians predominantly receive positive sentiment. These findings align with earlier investigations of social media corpora (Alamsyah et al., 2024; Steffen, 2025; Yarchi & Boxman-Shabtai, 2025) and suggest that user-generated content, particularly comment sections from AJ and TRT, contains substantially higher levels of pro-Palestinian sentiment than other outlets. At the same time, pro-Palestinian sentiment frequently co-occurs with negative evaluations of Israel and Zionism, and in some cases with expressions that portray militant actors as freedom fighters. The circulation of such narratives has not only increased in volume but also become more professionalized. Short-form video formats on platforms such as YouTube and TikTok accelerate dissemination via algorithmic recommendation systems that deliver such content directly—regardless of user intent (Cakmak et al., 2025). Optimized for engagement, these systems amplify emotionally charged material and thus contribute to affective polarization.

Addressing the second research question (RQ2), which investigates temporal and cross-platform dynamics, the analysis reveals that these affective patterns are not episodic but structurally persistent. Negative sentiment toward Israel and Zionists remains stable over time and across outlets, whereas Palestine and Palestinians receive consistently positive evaluations. The persistence of these sentiment patterns across outlets and over time suggests that they reflect general ideological orientations within the corpus of comments. These findings are consistent with previous research on affective polarization (Nordbrandt, 2023; Lerman et al., 2024) and echo-chamber dynamics in online environments (Amendola et al., 2024), where repeated exposure to similar viewpoints may reinforce shared identities and beliefs. While the longitudinal findings show a persistence of these sentiment trajectories, the findings also reflect event-driven polarization, where world events may temporarily intensify existing attitudes. However, these events do not fundamentally alter the underlying ideological climate within the discourse. The findings also indicate that a portion of hostile comments is unrelated to the specific video content. In such cases, antisemitic and racist tropes surface even under videos with neutral or unrelated topics, showing that antagonistic sentiment toward Jews persists independently of immediate context.

The third research question (RQ3) focuses on the discursive and semiotic mechanisms that sustain this polarization. Much of the user-generated content not only focuses on the Israel–Hamas war directly but also debates the surrounding discourse in Western contexts, particularly protests and campus encampments organized by liberal, progressive, or religious groups advocating for solidarity with Gaza. Although these movements often claim to promote human rights, anti-racism, and social equity, some participants frame Jews who identify as Zionists as racist, white oppressors, or colonizers (Jikeli & Miehling, 2025; Nelson, 2025). The empirical data reflect this trend, showing how offline and online arenas are deeply intertwined: narratives chanted in street protests circulate in digital spaces, where they often intensify in tone. Many users focus on the “Palestinian cause” and, despite ideological differences, converge around anti-Israel rhetoric, calls for boycott, divestment, and sanctions, and the spread of social-justice-framed hate speech and Holocaust distortion. In these contexts, “Zionist” frequently functions as a proxy for “Jew.” Comparative evidence from other platforms supports this finding: a recent CyberWell report shows that 98% of such content violates community standards on Meta, yet 45% remains visible on TikTok (Or-El, 2024). Beyond the written word, semiotic markers play an important role in user-generated discourse. For example, emojis occur in over 18% of discourse segments related to predefined aspects. This makes them a substantial component of users’ communicative repertoires. However, since the dependency parser only retained text segments associated with aspect terms, this estimate should be viewed as a conservative lower bound. Across the broader comment corpus, emoji usage is likely considerably more prevalent, particularly in comments that rely solely on semiotic markers. The findings, however, suggest that emoji patterns often convey emotional and ideological signaling, which reinforces affective alignments through visual-symbolic cues that extend beyond written language.

## Conclusion

This study examined affective polarization in user-generated discourse on YouTube using ABSA, data aggregation over time, and a targeted seed list approach. Together, these methods provide a large-scale view of how ideological alignment and emotive intensity intersect in digital communication about the Israel–Hamas war.

ABSA: Large-scale analysis not only identifies the emotional climate but also reveals ideological alignment. Emotive markers are essential for tracing polarization across platforms. The data capture multiple forms of hate speech, including antisemitic, racist, and anti-Palestinian content. Many of these expressions do not appear as overt hate, but rather circulate through moralized language and visual intensifiers, such as emoji sequences and repetitive phrases, that sometimes make hostility appear as a friendly comment expressing empathy or solidarity. The ABSA model yields robust results: domain adaptation enables the detection of context-specific rhetoric, including dog whistles and covert forms of hate speech. Beyond its analytical accuracy, the model helps uncover political alignments that, while less frequent, signal potential support for religious or political violence and endorsement of terrorist organizations.

Longitudinal Dynamics: Sentiment aggregation over a twelve-month period (October 2023–October 2024) reveals stable patterns across outlets. Zionists consistently receive the most negative sentiment, particularly in the comment sections of Al Jazeera, TRT, and BBC, followed by Israel, which also skews negative but with lower polarity. Hamas elicits strong and steady negativity, whereas Palestine and Palestinians are evaluated largely positively across time and outlets. These trajectories indicate that sentiment toward aspect categories is not static. It shifts with events and media framing, reflecting both event-driven polarization and long-standing emotional alignments that persist regardless of the specific video topic. The persistence of these distributions raises important questions about the role of multimodal cues within the videos themselves and how visual framing, non-verbal cues, audio signals, and narrative composition can contribute to emotional reactions and reinforce delegitimization frames.

Seed list Analysis: The seed list analysis reveals the prevalence of anti-Israel and antisemitic discourse in user comments and replies. While the informal and multilingual nature of the data, which is rich in sarcasm, and coded expressions, poses challenges for stance detection, co-occurrence analysis suggests how historically charged vocabulary embeds ideological meaning. Israel is frequently portrayed as a “genocidal enterprise,” while Palestinians attract the most positive sentiment in comment sections of all four state-funded news outlets. While the majority of the discourse conveys negative sentiment toward Israel and Zionists, often through Holocaust inversion (“ZioNazi”), perpetrator–victim reversal, and coded references to Zionists, the corpus also exhibits hostility toward Palestinians. These comments use dehumanizing or denialist language (“there are no innocent Palestinians,” “they teach their kids to hate”), conflate Hamas with the civilian population, and portray Palestinians as culturally inferior or inherently violent. Together, these opposing patterns reveal a deeply polarized discourse that raises questions about the role of the video content itself. As the empirical data indicates, comments and replies to Shorts from TRT, AJ, and BBC are strongly partisan. Overall, the circulation of such content is neither new nor did it begin after October 7, 2023. What is striking is the scale of antisemitic and racist discourse, the persistence of polarization, the lack of effective countermeasures on mainstream platforms, and the growing rifts these dynamics produce in digital landscapes.

## Future Research

Further research should focus on systematically analyzing the video content itself. This is essential for understanding the broader context of user-generated content, as well as revealing the complex, bimodal relationship between visual and written content. While this study suggests that user-generated content enables robust, large-scale analysis of affective polarization occurring under YouTube Shorts, future work could benefit from examining how audiovisual elements shape these reactions. However, this requires a robust computational pipeline to systematically examine such content and draw conclusions from large-scale datasets. In other words, the affective and ideological dimensions of discourse cannot be understood solely through linguistic analysis.

### Funding Disclosure

None to declare.

### Conflicts of Interest

Not applicable.

### Relevant Institutional/Advisory Roles

Not applicable.

### AI/LLM Disclosure

The author used DeepL and Grammarly to improve the paper’s writing.

### Data Availability Statement

The empirical data analyzed in this study consist of user-generated comments and replies collected via the YouTube API. Due to platform data protection policies and institutional data privacy regulations, the underlying dataset cannot be publicly shared or distributed to third parties, including researchers outside the author’s research group. Access to the raw data is therefore restricted in accordance with YouTube’s Terms of Service and university ethical guidelines.

### Ethics Statement

This study was conducted in accordance with institutional IRB approval and ethical research standards. It shows user-generated content that includes sensitive and potentially harmful language, such as expressions that may endorse or glorify violence. These examples are necessary to address our research questions and serve solely for illustrative purposes.

### Limitations

This study focuses on the content of comments rather than the characteristics of users or accounts. The study design evaluates the robustness of computational linguistic analyses applied to user-generated content. Unlike network analyses that examine coordinated participation, this study does not attempt to identify coordinated campaigns or detect automated activity. Therefore, the presence of coordinated behavior, audience self-selection, or automated participation cannot be ruled out.

## Acknowledgements

This work used Jetstream2 (https://jetstream-cloud.org/) at Indiana University through allocation SOC260034 from the Advanced Cyberinfrastructure Coordination Ecosystem: Services & Support (ACCESS) (https://access-ci.org/) program, which is supported by National Science Foundation grants #2138259, #2138286, #2138307, #2137603, and #2138296.

# Appendix

**Table A1.** Sentiment frequency (n) by aspect and outlet.

| Aspect | Outlet | Negative | Neutral | Positive | Total_N |
| --- | --- | --- | --- | --- | --- |
| Hamas | AJ | 32,004 | 10,929 | 1,156 | 44,089 |
| Israel | AJ | 49,418 | 27,100 | 11,448 | 87,966 |
| Jews | AJ | 7,907 | 8,551 | 1,548 | 18,006 |
| Muslims | AJ | 6 | 3 | 0 | 9 |
| Palestine | AJ | 8,093 | 10,565 | 34,221 | 52,879 |
| Palestinians | AJ | 6,877 | 9,508 | 10,749 | 27,134 |
| Zionists | AJ | 4,987 | 606 | 36 | 5,629 |
| Hamas | BBC | 1,622 | 578 | 78 | 2,278 |
| Israel | BBC | 1,845 | 1,308 | 465 | 3,618 |
| Jews | BBC | 367 | 436 | 56 | 859 |
| Muslims | BBC | 186 | 176 | 54 | 416 |
| Palestine | BBC | 281 | 399 | 428 | 1,108 |
| Palestinians | BBC | 343 | 436 | 280 | 1,059 |
| Zionists | BBC | 99 | 11 | 0 | 110 |
| Hamas | DW | 437 | 238 | 17 | 692 |
| Israel | DW | 473 | 357 | 140 | 970 |
| Jews | DW | 0 | 1 | 0 | 1 |
| Palestine | DW | 89 | 131 | 191 | 411 |
| Palestinians | DW | 77 | 123 | 73 | 273 |
| Hamas | TRT | 76,040 | 24,796 | 3,046 | 103,882 |
| Israel | TRT | 85,069 | 60,420 | 29,919 | 175,408 |
| Jews | TRT | 13,406 | 21,298 | 4,525 | 39,229 |
| Muslims | TRT | 7,981 | 12,463 | 7,515 | 27,959 |
| Palestine | TRT | 23,034 | 29,363 | 104,770 | 157,167 |
| Palestinians | TRT | 16,677 | 22,816 | 25,402 | 64,895 |
| Zionists | TRT | 6,086 | 1,220 | 84 | 7,390 |